\pdfoutput=1
\documentclass[utf8]{FrontiersinHarvard}

\usepackage{url,hyperref,lineno,microtype,subcaption}
\hypersetup{hidelinks}
\usepackage[onehalfspacing]{setspace}

\usepackage{multirow}
\usepackage{amsfonts,mathrsfs,mathtools,bm}
\usepackage{textcomp}
\usepackage{booktabs,tabularx}
\usepackage{algorithm}
\usepackage{algorithmicx}
\usepackage{algpseudocode}

\theoremstyle{definition}
\newtheorem{definition}{Definition}
\theoremstyle{remark}

\DeclareMathOperator*{\argmin}{arg\,min}

\providecommand{\R}{\mathbb{R}}
\newcommand{\Prob}{\mathbb{P}}
\newcommand{\norm}[1]{\left\lVert#1\right\rVert}
\newcommand{\eps}{\varepsilon}
\newcommand{\calC}{\mathcal{C}}
\newcommand{\calD}{\mathcal{D}}
\newcommand{\calX}{\mathcal{X}}
\newcommand{\calY}{\mathcal{Y}}
\newcommand{\calA}{\mathcal{A}}
\newcommand{\calF}{\mathcal{F}}
\newcommand{\calM}{\mathcal{M}}
\newcommand{\calU}{\mathcal{U}}
\newcommand{\calO}{\mathcal{O}}
\newcommand{\calB}{\mathcal{B}}

\def\keyFont{\fontsize{8}{11}\helveticabold }
\def\firstAuthorLast{Allami {et~al.}}
\def\Authors{Ali Ataeemh Allami\,$^{1,*}$, Mustafa N. Mnati\,$^{1}$, Nawar S. Alseelawi\,$^{1}$, Faisal Alsaedi\,$^{2}$ and Shahab Abdulla\,$^{3}$}
\def\Address{$^{1}$University of Misan, Amarah, Maysan, Iraq \\
$^{2}$KDcare ABA Services, Michigan, USA \\
$^{3}$University of Southern Queensland, Toowoomba, Queensland, Australia}
\def\corrAuthor{Ali Ataeemh Allami}
\def\corrEmail{ali\_ataeemh@uomisan.edu.iq}

\begin{document}
\onecolumn
\firstpage{1}

\title[PBFL-OP for ABA Outcome Prediction]{PBFL-OP: Personalized Behavioral Federated Learning for Outcome Prediction in ABA Therapy}

\author[\firstAuthorLast ]{\Authors}
\address{}
\correspondance{}
\extraAuth{}

\maketitle

\begin{abstract}
\section{}
Applied behavior analysis (ABA) is an established treatment for neurodevelopmental conditions. Two barriers block data-driven clinical decision support in ABA: single-institution cohorts are too small to capture treatment heterogeneity, and privacy regulations restrict the pooling of behavioral records. We introduce PBFL-OP (Personalized Behavioral Federated Learning for Outcome Prediction), a federated learning system that predicts skill acquisition rate and classifies Discrete Trial Training (DTT) versus Natural Environment Training (NET) protocols without centralizing session logs. Each site keeps its temporal encoder on site and shares only its prediction heads. The heads are trained by first-order meta-learning with proximal personalization, and every transmitted update is clipped and perturbed with Gaussian noise. We evaluated 13 methods and references on a synthetic five-site cohort of 710 clients calibrated to published ABA norms, over three seeds. PBFL-OP classified protocols with Cohen's $\kappa{=}1.000$ on every seed and site, a score the synthetic labels allow by construction, against $0.958$ pooled ($0.907$ site mean) for FedAvg with a standard server step. For acquisition rate, PBFL-OP reached a mean squared error (MSE) of $3.112\pm0.290$, above FedAvg with a standard server step ($2.494\pm0.026$) and a constant-mean predictor ($2.502$). Noise multipliers of 1 and 100 gave MSE of $3.112$ and $3.246$, so the shared heads contribute little to acquisition-rate accuracy in this cohort. The nominal budget $\varepsilon{=}1.435$ corresponds to $\varepsilon{=}2.34$ under exact accounting, which assumes per-record clipping that the implementation does not enforce.

\tiny
\keyFont{\section{Keywords:} Personalized federated learning, Applied behavior analysis, R\'{e}nyi differential privacy, Meta-learning, Non-IID heterogeneity, Outcome prediction}
\end{abstract}

\section{Introduction}\label{sec:introduction}

Precision medicine recognizes that population-average treatment effects
are poor proxies for individual clinical decisions~\citep{Collins2015,Topol2019}.
The same limitation applies to ABA therapy, a widely evaluated intervention for Autism Spectrum Disorder
(ASD)~\citep{Lovaas1987,Cooper2020}. However, clinical practice remains governed by heuristics and single-case designs that do not generalize across the extreme phenotypic diversity of the ASD spectrum~\citep{Howlin2009,Weitlauf2014}.

ABA delivers two modalities, Discrete Trial Training (DTT)
and Natural Environment Training (NET). They differ in their theories of
behavioral change, sensitivity to learner baseline repertoires and
longitudinal acquisition trajectories~\citep{Smith2001,Ingersoll2010,Delprato2001}.
DTT structures therapist-initiated trials in a distraction-minimized
environment with massed practice and systematic prompt fading, while NET embeds
learning opportunities within child-directed activities using motivational
operations and incidental teaching~\citep{McGee1999,Koegel2012}. A central question, \emph{which modality, for which child, at what stage},
remains unresolved because studies are underpowered relative to
the moderating variable space~\citep{Orinstein2014,Kasari2014}.

Answering it requires large, diverse longitudinal datasets.
Single ABA sites typically serve 50--400 clients under institution-specific
intake criteria, assessment batteries and service philosophies, which
leaves too few clients per site to estimate how outcomes vary across
phenotypes. Multi-institution aggregation is therefore
necessary.

The Health Insurance Portability and Accountability Act (HIPAA)~\citep{HIPAA2013}, the General Data Protection Regulation (GDPR)~\citep{GDPR2016} and equivalent instruments
classify ABA session records, discrete trial data sheets, frequency logs,
antecedent-behavior-consequence records and reinforcement schedules as protected health information (PHI). These systems impose
substantial legal, logistical and governance barriers to centralizing such
records; federated architectures offer a practical route to
multi-institution analysis without requiring pooled data transfer.

Table~\ref{tab:datasets} surveys datasets relevant to ABA outcome prediction. No existing resource provides the combination of session-level behavioral logs, standardized psychometric assessments (Vineland-3 and the Autism Diagnostic Observation Schedule, Second Edition, ADOS-2), protocol labels and longitudinal acquisition trajectories required for a multi-site outcome prediction model. Individual clinics hold such data but cannot share it; a federated system can use the data without transferring records.

\begin{table}[!ht]
\caption{Survey of publicly available datasets relevant to ABA outcome prediction.
V3: Vineland-3 composites; TTC: session-level trials-to-criterion logs;
PL: DTT/NET protocol labels; NIMH: National Institute of Mental Health; DUA: data use agreement; IRB: institutional review board; EIBI: early intensive behavioral intervention.}
\label{tab:datasets}
\centering
\scriptsize
\setlength{\tabcolsep}{3pt}
\renewcommand{\arraystretch}{1.25}
\begin{tabularx}{\textwidth}{
  >{\raggedright\arraybackslash}p{3.6cm}
  >{\raggedright\arraybackslash}p{2.3cm}
  >{\raggedright\arraybackslash}p{1.5cm}
  >{\centering\arraybackslash}p{0.9cm}
  >{\centering\arraybackslash}p{1.0cm}
  >{\centering\arraybackslash}p{1.2cm}
  >{\raggedright\arraybackslash}X}
\hline
\textbf{Dataset / Source} & \textbf{Type} & \textbf{$N$} & \textbf{V3}
  & \textbf{TTC} & \textbf{PL} & \textbf{Access and Barrier to Use} \\
\hline
NIMH Data Archive (NDA)~\citep{NDA2013} & Diagnostic, neuroimaging
  & $>$50{,}000 & Partial & No & No
  & DUA + IRB; no session-level ABA data; application takes 3--6 months \\
SPARK (Simons Foundation)~\citep{SPARK2018} & Genetic + phenotypic & $>$50{,}000
  & Yes & No & No
  & Application required; no therapy session data or protocol records \\
ABIDE I / II~\citep{DiMartino2014,DiMartino2017} & fMRI neuroimaging & 2{,}156 & No & No & No
  & Open; brain imaging only, no behavioral therapy records \\
UCLA EIBI Study~\citep{Lovaas1987} & Early intensive ABA & ${\approx}$40
  & Yes & Partial & No
  & Not released; $n{<}50$ \\
Sallows \& Graupner~\citeyearpar{Sallows2005} & Replicated EIBI & 23
  & Yes & Partial & DTT only
  & Not released; single protocol; $n{=}23$ \\
Behavioral Innovations~\citep{BehavioralInnovations} & Multi-site ABA outcomes & 1{,}141
  & Yes & No & No
  & Proprietary; aggregate summary statistics only \\
Howlin \emph{et al.} follow-up~\citeyearpar{Howlin2009} & Long-term ABA outcomes
  & 138 & Yes & No & No
  & Not released; adult follow-up cohort, no session logs \\
Kaggle / UCI ASD Screening~\citep{Thabtah2017children,Thabtah2017adolescent} & Screening / diagnosis & 292--1{,}054
  & No & No & No
  & Open; diagnostic screening only, no therapy or outcome data \\
\hline
\end{tabularx}
\end{table}

Federated Learning (FL), proposed by McMahan \emph{et
al.}~\citeyearpar{McMahan2017}, addresses this by training models at the
data-generating sites while transmitting only gradients or parameters.
Yet Federated Averaging (FedAvg) degrades when client data are not independent and identically distributed (non-IID)~\citep{Li2020fedprox}, precisely the condition in multi-institution
ABA, where a DTT-dominant EIBI clinic and a NET-dominant adolescent
program generate distributions whose relationship between learner features
and outcomes differs structurally. Naive averaging produces a global model
that represents neither site adequately, a failure mode formalized as
\emph{client drift}~\citep{Karimireddy2020}.

\subsection{Our Contributions}

This paper presents PBFL-OP, a federated learning system with three components: (i) a first-order meta-learning scheme for the shared prediction heads; (ii) on-site proximal personalization, in which each site's temporal encoder never leaves the site; and (iii) R\'{e}nyi Differential
Privacy~\citep{Mironov2017} with adaptive clipping of each transmitted head update. 

Our contributions are as follows:
\begin{enumerate}
\item We propose PBFL-OP, a federated learning system designed for ABA outcome prediction. We combine the clinical assessments that Board Certified Behavior Analysts (BCBAs) collect at intake without those records ever leaving the originating institution.
\item A split federation keeps each site's temporal encoder on site and shares only the three prediction heads (12{,}483 of 791{,}875 parameters, $1.6\%$). A meta-learned initialization of the heads is followed by on-site proximal personalization, so a DTT-dominant clinic and a naturalistic clinic contribute to the same federated model.
\item Each transmitted head update is clipped and perturbed with Gaussian noise before it leaves the site. We report nominal and exact R\'{e}nyi accounting. At the default operating point the nominal budget is $\varepsilon=1.435$ and the exact subsampled-Gaussian value is $\varepsilon=2.34$, which corresponds to a membership-inference advantage bound of $0.825$. Both values assume per-record clipping, and Section~\ref{sec:limitations} identifies the gap between that assumption and the implementation.
\item We evaluate PBFL-OP on five synthetic sites calibrated to published ABA norms. We report every method next to diagnostic references (an untrained network, a constant predictor, and FedAvg and FedProx with a standard server step), so that readers can judge the size of each gain. The code, saved results and figures are available in a public repository.
\end{enumerate}

The rest of the paper is organized as follows: Section~\ref{sec:related} reviews predictive modeling in neurodevelopmental interventions, FL in clinical health records
and personalized FL paradigms. Section~\ref{sec:problem} formalizes the ABA
clinical network model, bi-level objective and privacy threat model.
Section~\ref{sec:algorithm} describes the three-phase PBFL-OP protocol. Section~\ref{sec:evaluation} reports cohort design,
benchmark comparisons and all results. Section~\ref{sec:limitations} discusses limitations, and Section~\ref{sec:conclusion} states
conclusions.
\section{Related Work}\label{sec:related}

Early ABA outcome prediction relied on linear mixed-effects
models~\citep{Sallows2005,Hayward2009}, which established that baseline
Vineland-3 composites and pre-treatment imitation repertoires predict
24-month skill acquisition in EIBI cohorts. Accuracy figures from these
single-site studies are, however, difficult to compare: outcome
definitions vary across research groups, and sample sizes are small
enough to make cross-study synthesis unreliable. Multimodal sensor
fusion combining video, pose estimation and physiological signals has
also been explored for classifying behavioral states during
therapy~\citep{Li2023mmasd}, though none of that work links the
resulting state estimates to longitudinal acquisition outcomes.

These approaches share a common limitation. Models fitted to a single institution overfit to site-specific confounders, such as therapist variability and session scheduling. Whether a model trained at
one clinic generalizes to another is rarely tested. To our knowledge, no published ABA prediction
model has demonstrated reliable cross-site generalization, and none
treats DTT-versus-NET protocol selection as an explicit prediction
target.

Federated learning has shown that high-quality collaborative models can
be trained without centralizing patient data across a range of clinical
domains~\citep{Rieke2020,Sheller2020,Dayan2021}. Brain tumor segmentation
federated across multiple sites has approached the accuracy of a
centralized model~\citep{Sheller2020}; COVID-19 mortality prediction has
been demonstrated at scale across 20 hospitals~\citep{Dayan2021}; and
federated training on distributed electronic health record (EHR) data has produced competitive intensive care unit (ICU) mortality and length-of-stay estimates~\citep{Huang2019}.

Performance degradation relative to centralized training scales with
inter-site distributional heterogeneity~\citep{Li2020fedprox}. Gradient
updates must remain private against both passive observers and Byzantine
participants. This is a compound requirement that noise addition alone does not satisfy~\citep{aljumaily2026pvbrf}. Sequential learning systems present a
second constraint: where gradient updates encode behavioral decision
trajectories rather than independent observations. Application-layer
anonymization cannot tighten the per-step privacy budget. Gradient-level differential privacy (DP) enforced before transmission is required~\citep{Allami2024rl}.
Multi-site ABA shares both properties. The sequential structure of model-agnostic meta-learning (MAML) inner-loop
adaptation makes per-round Gaussian perturbation of each transmitted update
the appropriate privacy primitive. For
behavioral health, where distributional heterogeneity is structural rather
than incidental, vanilla FL is insufficient. To the best of our knowledge, no existing federated healthcare framework handles the structural heterogeneity and longitudinal non-stationarity that define multi-site ABA data.

Personalized FL (PFL) methods are classified into four classes. (1) Global Regularization:
pFedMe~\citep{Dinh2020} and APFL~\citep{Deng2020} penalize local model
deviation from a global anchor. However, they assume static local distributions. (2) Meta-Learning:
Per-FedAvg~\citep{Fallah2020} adapts MAML~\citep{Finn2017} to FL. It produces
an initialization from which each client adapts with one gradient step.
FedMeta~\citep{Chen2018fedmeta} extends it to cross-domain transfer.
(3) Clustered FL: IFCA~\citep{Ghosh2020} and FedEM~\citep{Marfoq2021} assign clients to latent clusters. They align naturally with DTT/NET-separated sites, where protocol mix defines a stable inter-site partition that clustering could recover without explicit protocol labels~\citep{Ghosh2020,Marfoq2021}. FedEM models a mixture distribution over global components and can capture within-cluster
heterogeneity at the client level. Yet its latent-component structure
does not incorporate explicit DTT/NET protocol conditioning, and the
mixture weights are global to each client rather than head-specific.
(4) Architecture-Based: LG-FedAvg~\citep{Liang2020} separates shared
representation layers from personalized heads. Thus, it reduces communication at
the cost of requiring aligned feature spaces.

Three additional personalized FL methods are relevant. Ditto~\citep{Li2021ditto} solves a joint global-plus-local objective with a fairness regularizer. It improves equity across clients; however, like pFedMe, it transmits the full model, including the temporal encoder, to the server in every round.
MOON~\citep{Li2021moon} uses model-contrastive loss to align local
representations with the global model. This is effective for feature-space
non-IID shifts. However, it assumes a shared label space, whereas DTT and NET sites
have structurally different label distributions across skill domains.
FedBN~\citep{Li2021fedbn} handles feature-distribution shift via
site-specific batch normalization layers. This addresses input-space
non-IID but not the conditional distributional shift in $P(Y|X)$ that
characterizes DTT-versus-NET acquisition dynamics.

\textit{Critical Gap.} All four paradigms assume static or mildly dynamic
distributions, optimizing over fixed demographic vectors or image
coordinates. None models the protocol-contingent distributional shift that
occurs when a child transitions between DTT and NET, a shift that alters
the relationship between learner features (Vineland-3 and ADOS-2 scores) and outcomes (acquisition rate, mastery probability). A DTT-trained model
applied to a NET-dominant cohort will systematically misassign protocols
for learners whose acquisition depends on naturalistic motivational
operations. No PFL system combines a protocol-classification target with
site-resident temporal encoders and differentially private sharing of the
prediction heads alone. PBFL-OP treats protocol-contingent non-stationarity
as an explicit prediction target within this design.

\section{Problem Statement}\label{sec:problem}

BCBAs serve clients across clinics,
schools and home programs whose populations, intake criteria and dominant
protocols differ substantially. Each of these institutions holds intake
assessments and weekly acquisition records for its own clients, but no
single institution holds enough clients to learn how outcomes vary across
phenotypes and protocols. The prediction task is therefore shared, while
the data must stay where it was collected.

\begin{figure}[!ht]
	\centering
	\includegraphics[width=\textwidth]{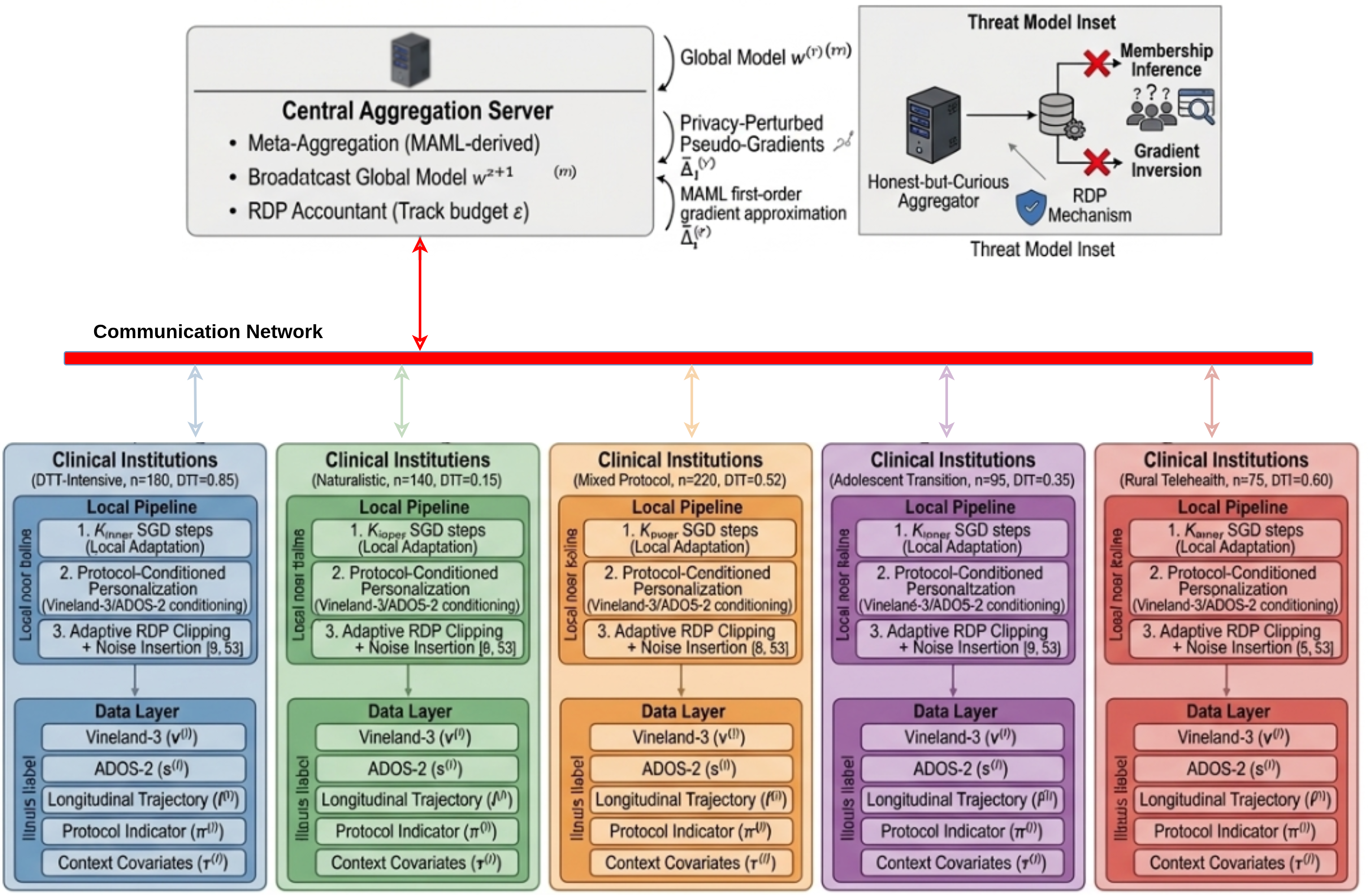}
	\caption{PBFL-OP System architecture}
	\label{fig:system_design}
\end{figure}

We formalize the problem as follows: For every client, the system must predict two outcomes: the skill acquisition rate and the DTT/NET protocol label. These predictions must be learned jointly by $N$ institutions under three constraints. First, raw client records never leave their institution. Second, the institutions differ in their protocol mix and client profiles, so a single averaged model fits none of them well. Third, the aggregation server may attempt to infer client information from the updates it receives.
Fig.~\ref{fig:system_design} illustrates the resulting architecture. The
remainder of this section defines the clinical network and its data,
the learning objective that addresses
heterogeneity and the threat model and
privacy guarantees.

\begin{definition}[Multi-Institution ABA Clinical Network]
	Let $\calC = \{C_1,\ldots,C_N\}$ denote $N$ independent ABA provider
	institutions. Each $C_i$ holds private dataset $\calD_i =
	\{(x_j^{(i)},y_j^{(i)})\}_{j=1}^{n_i}$ drawn i.i.d.\ from
	$\Prob_i(X,Y)$ over $\calX \subseteq \R^{5\times T}$ and
	$\calY \subseteq \R \times [0,1] \times \{0,1\}$. Raw client records never
	leave $C_i$.
\end{definition}

\textit{Feature representation.} Each client is encoded as a
five-channel sequence over $T=52$ weekly steps
(Eq.~\eqref{eq:feature_vector}):
\begin{equation}
	x_j^{(i)} = \bigl[v_j,\, s_j,\, \pi_j,\, a_j,\, \ell_{j}\bigr] \in \R^{5\times T},
	\label{eq:feature_vector}
\end{equation}
where $v_j$ is the Vineland-3 Adaptive Behavior Composite
(ABC)~\citep{Sparrow2016}, $s_j$ is the ADOS-2 Calibrated Severity Score
(CSS)~\citep{Lord2012}, $\pi_j\in\{0,1\}$ indicates whether the client
receives DTT ($1$) or NET ($0$), and $a_j$ is the client's age. These four
values are normalized to $[0,1]$ and repeated at every step. The fifth
channel, $\ell_{j}\in[0,1]^T$, is the client's weekly skill acquisition
trajectory, normalized by its maximum.

\textit{Outcome representation.} We predict two clinically distinct
quantities and one auxiliary target (Eq.~\eqref{eq:outcome_vector}):
\begin{equation}
	y_j^{(i)} = \bigl[\rho_j,\, c_j,\, g_j\bigr],
	\label{eq:outcome_vector}
\end{equation}
where $\rho_j\in\R$ is the \emph{skill acquisition rate}, the number of
programs reaching mastery criterion per month and the standard ABA
progress metric~\citep{Sallows2005,Hayward2009}. Mastery criterion is
$\geq\!80\%$ correct responding across three consecutive supervised
sessions~\citep{Cooper2020}. The quantity $c_j\in[0,1]$ is the client's
mastery probability, and $g_j\in\{0,1\}$ is the DTT/NET protocol label.
PBFL-OP classifies the protocol label associated with each client record;
clinicians retain final treatment decisions.

\textit{Why ABA data are non-IID across sites.} A DTT-dominant clinic
(Site A: $\pi^{\mathrm{DTT}}{=}0.85$, Vineland ABC $=60$, CSS $=7.2$)
and a NET clinic (Site B: $\pi^{\mathrm{DTT}}{=}0.15$, ABC $=78$, CSS
$=4.1$) differ not only in demographics but in the \emph{relationship}
between features and outcomes. DTT accelerates initial acquisition at the
cost of generalization; NET promotes generalization at the cost of slower
early criterion attainment~\citep{Smith2001,Ingersoll2010}. We quantify
this shift with the Wasserstein-1 distance $\mathrm{W}_1$ between the
acquisition-rate distributions of each pair of sites. Across the ten site
pairs of our synthetic cohort (Fig.~\ref{fig:wasserstein}), $\mathrm{W}_1$
ranges from $0.366$ (Sites~A and~C) to $1.504$ (Sites~A and~D), with mean
$0.779$ (standard deviation $0.359$) programs/month.

\subsection{Bi-Level Optimization}

The per-site risk (Eq.~\eqref{eq:local_risk}) aggregates prediction error
across each institution's cohort:
\begin{equation}
	F_i(w_i) = \frac{1}{n_i}\sum_{j=1}^{n_i}\ell\bigl(\calF(x_j^{(i)};w_i),\,y_j^{(i)}\bigr),
	\label{eq:local_risk}
\end{equation}
where $\calF(\cdot\,;w_i)$ is the predictive model with
institution-specific weights $w_i$. The composite loss
(Eq.~\eqref{eq:composite_loss}) penalizes all three targets:
\begin{equation}
	\ell(\hat{y},y) =
	\underbrace{(\hat{\rho}-\rho)^2}_{\text{(i) acquisition rate}}
	+ \lambda_m\cdot\underbrace{\mathrm{BCE}(\hat{c},c)}_{\text{(ii) mastery probability}}
	+ \gamma\cdot\underbrace{\mathrm{BCE}(\hat{g},g)}_{\text{(iii) DTT/NET classification}},
	\label{eq:composite_loss}
\end{equation}
where BCE is binary cross-entropy and $\lambda_m=0.3$, $\gamma=0.5$
weight the mastery and protocol terms.

\textit{The PBFL-OP Objective} (Eq.~\eqref{eq:pfl_objective}):
\begin{equation}
	\min_{\{\theta_i,\phi_i\},\phi}\;\frac{1}{N}\sum_{i=1}^N\Bigl[F_i(\theta_i,\phi_i)+\frac{\lambda}{2}\norm{\phi_i-\phi}^2\Bigr],
	\label{eq:pfl_objective}
\end{equation}
where each site model $w_i=(\theta_i,\phi_i)$ splits into a temporal
encoder $\theta_i$ that never leaves $C_i$ and prediction heads $\phi_i$
(acquisition rate, mastery, protocol). The global parameter $\phi$ holds
the shared heads that encode cross-network behavioral principles. As
$\lambda\to\infty$, all $\phi_i\to\phi$; as $\lambda\to 0$, each site
model converges to its isolated local optimum. A high $\lambda$ suits
sites with similar intake criteria and protocols, and a low $\lambda$
suits structurally different populations. All experiments use
$\lambda=0.1$.

Newly enrolled clients may have only two to four weeks of data when
protocol classification is performed, so the shared heads should support
rapid adaptation to each site. We therefore optimize $\phi$ toward the
MAML-inspired meta-objective (Eq.~\eqref{eq:maml_objective}):
\begin{equation}
	\min_\phi\;\frac{1}{N}\sum_{i=1}^N F_i\!\bigl(\theta_i,\;\phi - \alpha_{\mathrm{inner}}\nabla_\phi F_i(\theta_i,\phi)\bigr).
	\label{eq:maml_objective}
\end{equation}
Phase~1 approximates Eq.~\eqref{eq:maml_objective} with a first-order,
Reptile-style update~\citep{Nichol2018}: each site loads $\phi^{(r)}$
into its model, runs $K_{\mathrm{inner}}$ gradient steps and returns the
head pseudo-gradient
$\Delta_i^{(r)}=\phi^{(r)}-\phi_i^{(r,K_{\mathrm{inner}})}$, which avoids
second-order Hessian computation. In Phase~2, $K_{\mathrm{pers}}=20$
proximal gradient steps refine the full site model, warm-started from the
previous round's checkpoint. The proximal penalty in
Eq.~\eqref{eq:personalization} anchors the heads to $\phi^{(r+1)}$, while
the encoder adapts to the site without regularization toward shared
parameters.

\subsection{Threat Model}
ABA trial records capture response sequences across named skill
programs tied to specific therapist identifiers and session timestamps,
so they carry higher privacy risk than typical EHR data. Standard HIPAA
de-identification procedures do not remove these behavioral signatures.
Transmitting unprotected model updates computed over these records
therefore opens two attack surfaces: membership inference and gradient
inversion.

\begin{definition}[Honest-but-Curious Aggregator]\label{def:threat}
	The server $\calA$ executes aggregation faithfully but attempts to infer
	client information from the transmitted head updates
	$\{\tilde{\Delta}_i^{(r)}\}$ via:
	(1)~\textit{Membership Inference}~\citep{Shokri2017,Nasr2019}, determining
	whether $(x_*,y_*)\in\calD_i$, which exposes a child's diagnostic history
	to an unauthorized party;
	(2)~\textit{Gradient Inversion}~\citep{Zhu2019}, reconstructing
	$\tilde{x}_*\approx x_*$ by solving
	$\argmin_{\tilde{x}}\norm{\nabla_\phi\ell(\calF(\tilde{x};w),\tilde{y})-\tilde{\Delta}_i^{(r)}}_2^2$,
	which risks PHI exposure equivalent to reconstructing a client's
	discrete-trial data sheet and triggers notification obligations under
	HIPAA.
\end{definition}

\begin{definition}[$(\eps,\delta)$-Differential Privacy~\citep{Dwork2014}]
	$\calM:\calU\to\calO$ satisfies $(\eps,\delta)$-DP if for all adjacent
	datasets $D,D'$ differing by one client record and all measurable
	$S\subseteq\calO$:
	$\Prob[\calM(D)\in S]\leq e^\eps\cdot\Prob[\calM(D')\in S]+\delta$.
	Smaller $\eps$ provides stronger protection at the cost of higher noise.
\end{definition}

\begin{definition}[R\'{e}nyi Differential Privacy (RDP)~\citep{Mironov2017}]\label{def:rdp}
	$\calM$ satisfies $(\alpha,\eps_\alpha)$-RDP if
	$D_\alpha(\calM(D)\|\calM(D'))\leq\eps_\alpha$, converting to
	$(\eps,\delta)$-DP via
	$\eps(\delta)\leq\eps_\alpha+\frac{\log(1/\delta)}{\alpha-1}$. We use
	RDP because its composition theorem gives tighter cumulative accounting
	across $R=50$ rounds than na\"{i}ve sequential composition of per-round
	$(\eps,\delta)$-DP guarantees.
\end{definition}

\section{The PBFL-OP Protocol}\label{sec:algorithm}

\begin{figure}[!ht]
    \centering
    \includegraphics[width=\textwidth]{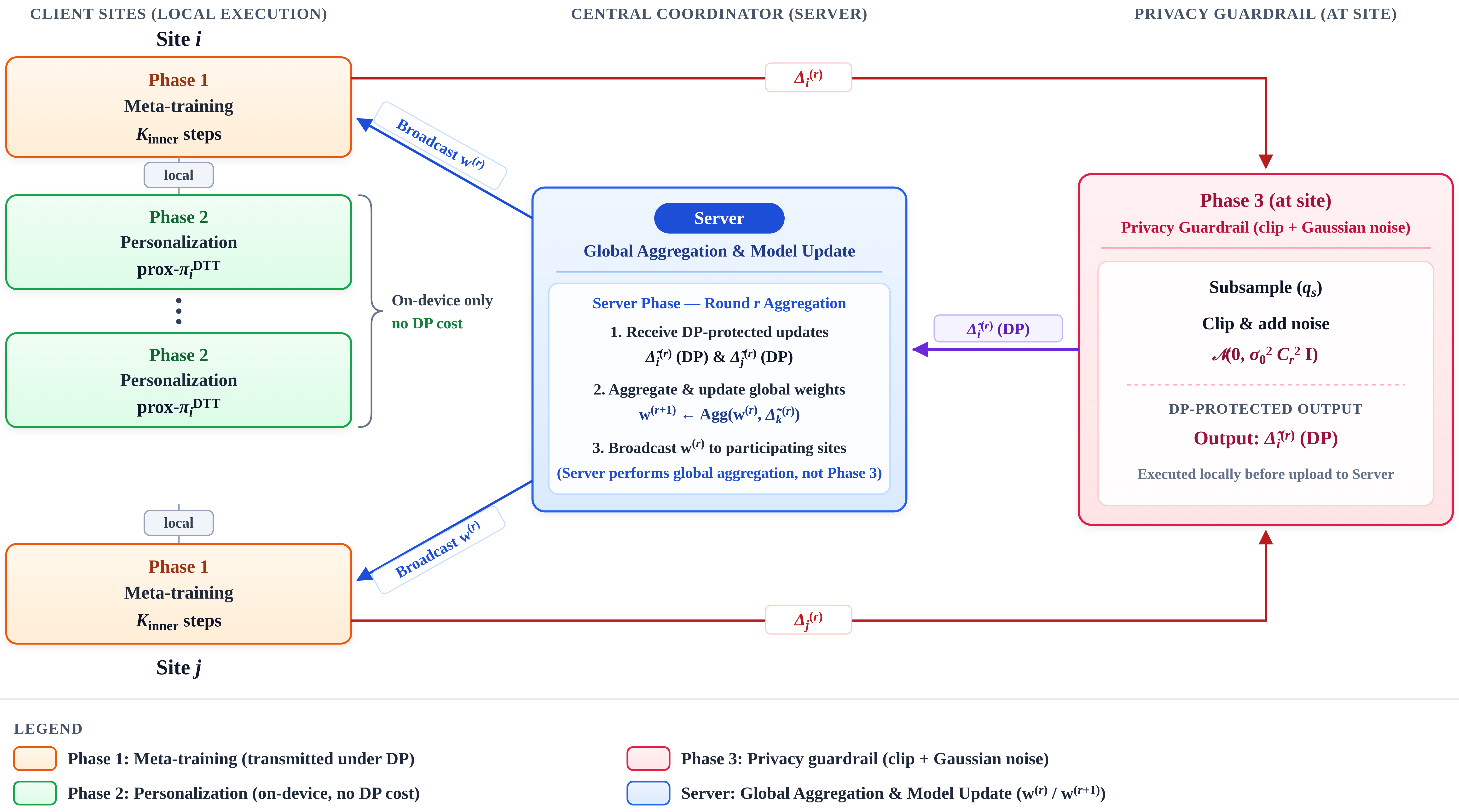}
    \caption{Per-round execution of PBFL-OP}
    \label{fig:arch}
\end{figure}

PBFL-OP runs three phases per communication round $r$ (Fig.~\ref{fig:arch}): (i) Meta-Aggregation, (ii) Local Adaptive Personalization and (iii) Privacy Guardrail Enforcement.

\subsection{Phase 1: Meta-Aggregation}

In this phase, we build the population-level behavioral prior. The
global heads $\phi^{(r)}$ encode acquisition patterns shared across all
phenotypes and institutions. For instance, higher Vineland-3
Communication scores reach criterion faster regardless of
delivery modality~\citep{Sallows2005}. We extract the cross-site
regularities without moving any discrete-trial records off-site.

Each site $C_i$ initializes its model from its own encoder
$\theta_i^{(r)}$ and the global heads $\phi^{(r)}$, then runs
$K_{\mathrm{inner}}$ stochastic gradient descent (SGD) steps on its ABA data
(Eq.~\eqref{eq:local_sgd}):
\begin{equation}
w_i^{(r,k+1)} = w_i^{(r,k)} - \eta_{\mathrm{local}}\cdot\hat{\nabla}F_i(w_i^{(r,k)};\calB_i^{(r,k)}).
\label{eq:local_sgd}
\end{equation}
The head pseudo-gradient
$\Delta_i^{(r)}=\phi^{(r)}-\phi_i^{(r,K_{\mathrm{inner}})}$ encodes how
$C_i$'s ABA data pulled the shared heads: its DTT/NET ratio,
acquisition patterns and learner severity profile. After privacy
perturbation (Phase~3), the server aggregates:
\begin{equation}
\phi^{(r+1)} = \phi^{(r)} - \eta_{\mathrm{server}}\cdot\frac{\sum_i n_i\tilde{\Delta}_i^{(r)}}{\sum_i n_i}.
\label{eq:aggregation}
\end{equation}
Following the standard FedAvg convention to weight $n_i$ \citep{McMahan2017}. Sample-size weighting reflects empirical data density but amplifies the influence of larger sites rather than equalizing it across participants. The effect of
equal-weight aggregation on small-site personalization is left for future
work.

\subsection{Phase 2: Local Adaptive Personalization}

The global model captures population-wide patterns. However, it cannot reflect any
individual site's demographics. Therefore, each site fine-tunes its full
model to its own cohort by solving (Eq.~\eqref{eq:personalization}):
\begin{equation}
(\theta_i^*,\phi_i^*) = \argmin_{\theta_i,\phi_i}\;F_i(\theta_i,\phi_i)+\frac{\lambda}{2}\norm{\phi_i-\phi^{(r+1)}}^2,
\label{eq:personalization}
\end{equation}
where the proximal term anchors the site's heads to the global prior and
the encoder $\theta_i$ specializes freely to the site's distribution.
Protocol information enters through the input: the per-client DTT
indicator $\pi_j$ is supplied as input channel~2 to the TCN at every
time step, so all three heads receive it directly. Each site's personalized
protocol-classification head then calibrates its decision threshold to the
site's DTT/NET mix without global averaging pressure. Sites delivering
85\% DTT (Site~A) train predominantly on massed discrete-trial
trajectories, whereas NET-dominant sites (Site~B,
$\pi_i^{\mathrm{DTT}}{=}0.15$) calibrate to incidental teaching
dynamics.

\subsection{Phase 3: Privacy Enforcement}

Before any update leaves a site, PBFL-OP applies a two-step privacy
mechanism to the head update: it first bounds the norm of the
transmitted update (clipping), then adds calibrated Gaussian noise to
prevent an observer from inferring which records were used. These
steps occur entirely at the site, so the aggregation server never receives
unprotected information.

ABA data sheets record response sequences across named programs linked to
therapist IDs and timestamps. Standard de-identification does not remove
these behavioral signatures. We enforce privacy at the update level
before any update leaves the site. Because the encoders never leave the
sites, the server observes only the $12{,}483$ head parameters, and the
noise is added in that $1.6\%$ subspace of the model.

\textit{Adaptive Clipping} sets the threshold at the $q_c$-th quantile of
the head-update norms observed in round $r$:
\begin{equation}
C_r = \mathrm{Quantile}_{q_c}\!\left(\bigl\{\norm{\Delta_i^{(r)}}_2\bigr\}_{i=1}^{N}\right).
\label{eq:clipping}
\end{equation}
The accounting in Eq.~\eqref{eq:cumulative_dp} treats $C_r$ as given.
Releasing the quantile itself through a private estimator~\citep{Andrew2021}
would add a small, separately accounted cost.

\textit{Poisson Subsampling.} At each local step $k$, site $C_i$ draws
a mini-batch $\mathcal{B}_i^{(r,k)}$ by including each client
independently with probability $q_s$, so
$|\mathcal{B}_i^{(r,k)}|\sim\mathrm{Poisson}(q_s n_i)$. If a draw is empty, the implementation substitutes one randomly chosen client, which departs slightly from the Poisson model.

\textit{Clip and Perturb.} Each site clips its head pseudo-gradient to
$\ell_2$-norm $C_r$ and adds Gaussian noise before transmission:
\begin{equation}
\tilde{\Delta}_i^{(r)} = \Delta_i^{(r)}\cdot\min\!\Bigl(1,\,\frac{C_r}{\norm{\Delta_i^{(r)}}_2}\Bigr)
  + \mathcal{N}\!\left(0,\sigma_0^2 C_r^2\mathbf{I}_p\right),
\label{eq:noise_injection}
\end{equation}
where $p=12{,}483$ is the number of shared head parameters and
$\sigma_0=1.0$ is the fixed noise multiplier. The local steps that produce
$\Delta_i^{(r)}$ draw their mini-batches $\mathcal{B}_i^{(r,k)}$ by Poisson
sampling at rate $q_s$.

\textit{Privacy Accounting.} We account for the cost under two sets of formulas. Nominal accounting uses the closed-form approximation $\eps_\alpha^{(r)}\leq q_s^2\alpha/(2\sigma_0^2)$ per round. After $R$ rounds and conversion to $(\eps,\delta)$-DP at $\delta=10^{-5}$,
\begin{equation}
\eps(\delta)\leq R\cdot\frac{q_s^2\cdot\alpha}{2\sigma_0^2}+\frac{\log(1/\delta)}{\alpha-1}
  = 1.435 \quad (R=50,\ \alpha=10),
\label{eq:cumulative_dp}
\end{equation}
where $q_s=0.025$ is the sampling rate and $\sigma_0=1.0$ the noise multiplier. The closed-form term holds for small $\alpha$ relative to $\sigma_0$, and it understates the cost at $\sigma_0=1$ and $\alpha=10$. Exact accounting evaluates the R\'{e}nyi divergence of the Poisson-subsampled Gaussian mechanism at integer orders~\citep{mironov2019}, composes it over $R=50$ steps and minimizes over $\alpha$. At $\sigma_0=1$ this gives $\eps=2.34$ at $\alpha=7$. Counting each of the $K_{\mathrm{inner}}=5$ local steps as a separate subsampled step gives $\eps=3.51$. Both exact values assume that one client changes a transmitted update by at most $C_r$ and that sampling amplification applies to that change. Section~\ref{sec:limitations} explains why the implementation does not establish this assumption. The running $\eps_{\mathrm{total}}$ counter in Algorithm~\ref{alg:pbfop} uses the nominal formula.

\textit{Phase~2 DP scope.} The RDP accounting in Eq.~\eqref{eq:cumulative_dp}
applies exclusively to the Phase~1 head pseudo-gradients, the only
quantities transmitted to the aggregation server. The encoders
$\theta_i$ are never transmitted. Phase~2 (Local Adaptive
Personalization) executes entirely on-device: the proximal gradient steps
in Eq.~\eqref{eq:personalization} update $(\theta_i,\phi_i)$ using
local mini-batches at rate $4q_s$, but the resulting personalized model
is never transmitted. No DP noise is applied in Phase~2, and Phase~2
computations contribute zero cost to the cumulative budget tracked by
Algorithm~\ref{alg:pbfop}. The $4q_s$ batch rate governs personalization
stability only.

\begin{algorithm}[t]
\caption{PBFL-OP Execution Loop}
\label{alg:pbfop}
\begin{algorithmic}[1]
\Require $N,R,K_{\mathrm{inner}},K_{\mathrm{pers}},\eta_{\mathrm{server}},\eta_{\mathrm{local}},\eta_{\mathrm{pers}},\lambda,\alpha_{\mathrm{inner}},\sigma_0,q_c,q_s,\alpha,\delta,\eps_{\max}$
\State Initialize $(\theta^{(1)},\phi^{(1)})$; set $(\theta_i^{(1)},\phi_i^{(1)})\leftarrow(\theta^{(1)},\phi^{(1)})$ for all $i$; $\eps_{\mathrm{total}}\leftarrow 0$
\For{$r=1,\ldots,R$}
  \State $\eps_{\mathrm{total}}\leftarrow\eps_{\mathrm{total}}+\dfrac{q_s^2\cdot\alpha}{2\sigma_0^2}$ \Comment{pre-transmission budget check}
  \If{$\eps_{\mathrm{total}}>\eps_{\max}$} \textbf{break} \EndIf
  \State \textbf{Broadcast} heads $\phi^{(r)}$ to all $C_i\in\calC_r$
  \For{each $C_i\in\calC_r$ \textbf{in parallel}} \Comment{Local Adaptation}
    \State $w_i^{(r,0)}\leftarrow(\theta_i^{(r)},\phi^{(r)})$ \Comment{local encoder, global heads}
    \For{$k=0,\ldots,K_{\mathrm{inner}}-1$}
      \State Draw $\mathcal{B}_i^{(r,k)}$ via Poisson sampling at rate $q_s$
      \State $w_i^{(r,k+1)}\leftarrow w_i^{(r,k)}-\eta_{\mathrm{local}}\nabla F_i(w_i^{(r,k)};\calB_i^{(r,k)})$
    \EndFor
    \State $\Delta_i^{(r)}\leftarrow\phi^{(r)}-\phi_i^{(r,K_{\mathrm{inner}})}$; compute $C_r$ via Eq.~\eqref{eq:clipping}
    \State $\tilde{\Delta}_i^{(r)}\leftarrow$ Eq.~\eqref{eq:noise_injection}; \textbf{transmit} to server
  \EndFor
  \State $\phi^{(r+1)}\leftarrow$ Eq.~\eqref{eq:aggregation} \Comment{Server Aggregation}
  \For{each $C_i\in\calC_r$ \textbf{in parallel}} \Comment{Local Personalization — no transmission}
    \State $(\theta_i,\phi_i)\leftarrow(\theta_i^{(r)},\phi_i^{(r)})$ \Comment{Warm-start from previous round's personalized model}
    \For{$k=0,\ldots,K_{\mathrm{pers}}-1$}
      \State Draw $\mathcal{B}_i^{\mathrm{pers}}$ via Poisson sampling at rate $4q_s$ \Comment{local only}
      \State $(\theta_i,\phi_i)\leftarrow(\theta_i,\phi_i) - \eta_{\mathrm{pers}}\bigl[\nabla F_i(\theta_i,\phi_i;\mathcal{B}_i^{\mathrm{pers}})+\lambda\,(0,\;\phi_i-\phi^{(r+1)})\bigr]$
    \EndFor
    \State $(\theta_i^{(r+1)},\phi_i^{(r+1)})\leftarrow(\theta_i,\phi_i)$ \Comment{never transmitted}
  \EndFor
\EndFor
\State Convert: $\eps(\delta)\leq\eps_{\mathrm{total}}+\frac{\log(1/\delta)}{\alpha-1}$
\State \Return $\phi^{(R+1)}$, $\{(\theta_i^{(R+1)},\phi_i^{(R+1)})\}$
\end{algorithmic}
\end{algorithm}

\section{Empirical Evaluation}\label{sec:evaluation}

Validating PBFL-OP on real data requires a multi-institution longitudinal
ABA dataset providing: (i) session-level DTT and NET logs with per-trial
response records; (ii) criterion-level mastery timestamps across behavioral
domains; (iii) Vineland-3 and ADOS-2 CSS at intake; and (iv) multi-site
provenance for federated partitioning. To the best of our knowledge, no such dataset exists publicly. ABA session logs are PHI under HIPAA~\citep{HIPAA2013} and Special Category data under GDPR Article~9~\citep{GDPR2016}. Longitudinal behavioral records resist de-identification because session timestamps, skill program names
and therapist identifiers together re-identify clients. The closest
available resources, DREAM~\citep{Billing2020} ($n{=}61$, single site, no
mastery labels), MMASD~\citep{Li2023mmasd} (therapy video, no DTT/NET
distinction), and UCI ASD screening datasets~\citep{Thabtah2017children,Thabtah2017adolescent}, each lack the structural requirements for longitudinal ABA outcome prediction.

In the absence of such a dataset, we evaluate on a statistically calibrated synthetic cohort. We set the parameters according to published ABA statistics~\citep{Sparrow2016,Lord2012,Sallows2005,Hayward2009}. All per-site values in Tables~\ref{tab:mse} and~\ref{tab:kappa} and all privacy--utility values in Table~\ref{tab:privacy} are from TCN training (seed $=42$, $R=50$). Table~\ref{tab:multiseed} reports the mean and sample standard deviation of every method over three initialization seeds ($\{42, 7, 123\}$) on the same cohort and split. The cohort and split are fixed, so the standard deviations reflect model initialization and mini-batch sampling, not cohort resampling.

\subsection{Multi-Site Cohort}

We construct a synthetic cohort ($N=5$ sites, $n=710$ clients) from
published ABA norms~\citep{Sparrow2016,Lord2012,Sallows2005}. Within each
site, clients are randomly partitioned into training (80\%) and test
(20\%) sets with a fixed split seed. Every method uses the shared hyperparameters
listed in Section~\ref{sec:baselines}, except where that section lists a method-specific setting. No method was tuned on the test sets. The test sets contain 36, 28, 44, 19 and 15 clients at Sites~A to~E. MSE and $\kappa$ values
are reported in two ways: pooled over all 142 test clients and as the mean of the five per-site values. For each client $j$ at site $i$,
we generate $T=52$ weeks of skill acquisition via the sigmoidal growth
model (Eq.~\eqref{eq:logistic_growth}):
\begin{equation}
\ell_{j,t}^{(i)} = \frac{L_j^{(i)}}{1+\exp\!\bigl(-k_j^{(i)}(t-t_{0,j}^{(i)})\bigr)}+\epsilon_{j,t},\quad\epsilon_{j,t}\sim\mathcal{N}(0,\sigma_\ell^2).
\label{eq:logistic_growth}
\end{equation}
Table~\ref{tab:sites} specifies each site's diagnostic profile, DTT/NET
ratio and acquisition rate distribution.

The generator sets the scale $L_j^{(i)}$ in proportion to the client's acquisition rate, $k_j^{(i)}$ from the ADOS-2 CSS and $t_{0,j}^{(i)}$ from the DTT indicator. Within a site, the acquisition rate is drawn independently of the intake scores and the DTT indicator. Because the trajectory channel is normalized by its maximum, the inputs carry information about the rate mainly through the site's intake distribution and through the noise floor of the normalized trajectory. The protocol label is the same function of the inputs at every site. The sites therefore differ in their marginal distributions, as measured by the Wasserstein distances below, and not in the relationship between features and outcomes that motivates personalization on real ABA data.

\begin{table}[!ht]
\centering
\caption{Synthetic Multi-Site Cohort. $\pi^{\mathrm{DTT}}$: DTT
service-hour fraction. $\mu_\rho$, $\sigma_\rho$: mean and SD of skill
acquisition rate (programs/month), calibrated to published ABA
norms~\citep{Sallows2005,Hayward2009}.}
\label{tab:sites}
\begin{tabular}{llccccc}
\toprule
\textbf{Site} & \textbf{Profile} & $n$ & $\pi^{\mathrm{DTT}}$ & $\mu_\rho$ (prog/mo) & $\sigma_\rho$ (prog/mo) \\
\midrule
A & Early Intensive DTT     & 180 & 0.85 & 3.2 & 1.4 \\
B & Naturalistic NET        & 140 & 0.15 & 2.1 & 1.8 \\
C & Mixed Protocol (Urban)  & 220 & 0.52 & 2.8$^\dagger$ & 1.5$^\dagger$ \\
D & Adolescent Transition   &  95 & 0.35 & 1.5 & 1.2 \\
E & Rural Telehealth        &  75 & 0.60 & 2.4 & 2.1 \\
\midrule
\multicolumn{2}{l}{\textbf{Total}} & \textbf{710} & & & \\
\bottomrule
\multicolumn{6}{l}{\footnotesize $^\dagger$Site~C rates follow a mixture of $\mathcal{N}(3.0,1.1^2)$ (weight 0.6) and}\\
\multicolumn{6}{l}{\footnotesize $\mathcal{N}(1.8,2.0^2)$ (weight 0.4), clipped to $[0.1,10]$; values are sample statistics.}
\end{tabular}
\end{table}

\begin{figure}[!ht]
  \centering
  \includegraphics[width=\columnwidth]{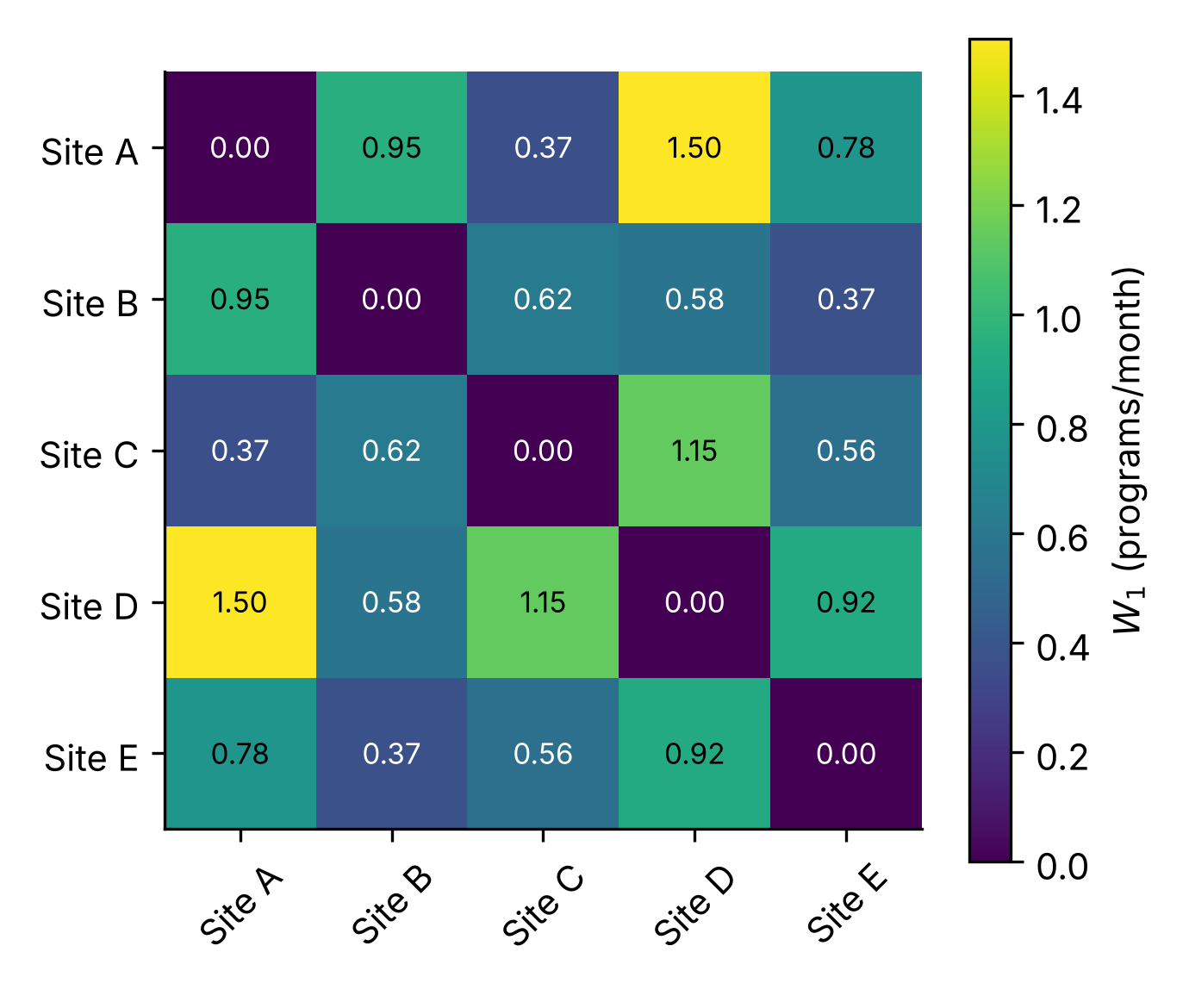}
  \caption{Pairwise Wasserstein-1 distances between site skill
  acquisition rate distributions (programs/month).}
  \label{fig:wasserstein}
\end{figure}

Fig.~\ref{fig:wasserstein} shows pairwise Wasserstein-1 distances
($\bar{\mathrm{W}}_1=0.779$, SD\,$=0.359$); the minimum is
$\mathrm{W}_1(\mathrm{A,C})=0.366$ and the maximum is
$\mathrm{W}_1(\mathrm{A,D})=1.504$.

\subsection{Baselines and Implementation}\label{sec:baselines}

We compare PBFL-OP against twelve other methods and references. Untrained initialization evaluates the randomly initialized network, and the constant predictor returns the pooled training mean of the acquisition rate and the majority protocol class. Centralized (oracle, privacy non-compliant) pools all records and serves as the reference upper bound. Local Only trains on each site's data alone. FedAvg~\citep{McMahan2017} averages model parameters across sites, and FedProx~\citep{Li2020fedprox} adds a proximal term to reduce client drift. Each of the two is run with the shared server step $\eta_s=0.01$ and with the standard server step $\eta_s=1$. pFedMe~\citep{Dinh2020} personalizes via a Moreau envelope. Per-FedAvg~\citep{Fallah2020} learns a first-order MAML initialization of the full model, without site-resident encoders or differential privacy. In our implementation each site's personalized Per-FedAvg model is warm-started from its previous round and tied to the global model by a proximal term on the encoder only ($\lambda=0.1$), rather than by the one-step adaptation from the global initialization of the original method. FedAvg+$\pi_{\mathrm{DTT}}$ weights each site's acquisition-rate loss by $1+\bar{\pi}_i^{\mathrm{DTT}}$, where $\bar{\pi}_i^{\mathrm{DTT}}$ is the site's mean DTT label. PBFL-OP (No Priv) is the privacy-free ablation, and PBFL-OP is the complete system. All methods receive the same five input channels, including the per-client DTT indicator.

All models use a three-layer TCN~\citep{Lea2017} ($d=128$, hidden $256$, kernel size 3, dilations 1, 2 and 4, dropout 0.1, batch normalization).
Shared hyperparameters are $R=50$, $K_{\mathrm{inner}}=5$, $K_{\mathrm{pers}}=20$,
$\eta_{\mathrm{server}}=0.01$, $\eta_{\mathrm{local}}=0.05$,
$\eta_{\mathrm{pers}}=0.01$ and $\lambda=0.1$. Mini-batches are Poisson-sampled at rate $q_s=0.025$, which yields about 4 clients per step at Site~C. Gradient norms are clipped at 5.0 in every method except FedAvg and FedAvg+$\pi_{\mathrm{DTT}}$. FedProx uses $\mu=0.1$, and pFedMe uses a regularization weight of 15 and a step size of 0.05. Training budgets differ: Local Only takes 250 steps per site, Centralized takes 1{,}250 steps with mini-batches of 14 clients, and the personalized methods take 250 shared steps plus 1{,}000 personalization steps per site. Privacy parameters are $\sigma_0=1.0$,
$q_c=0.90$, $q_s=0.025$, $\alpha=10$ and $\delta=10^{-5}$, which give a nominal $\eps=1.435$. The privacy sweep in Table~\ref{tab:privacy} sets $\sigma$
for each nominal target $\eps$ through the nominal formula at $\alpha=50$.

\subsection{Skill Acquisition Rate Prediction (MSE)}

\begin{figure}[!ht]
  \centering
  \includegraphics[width=\textwidth]{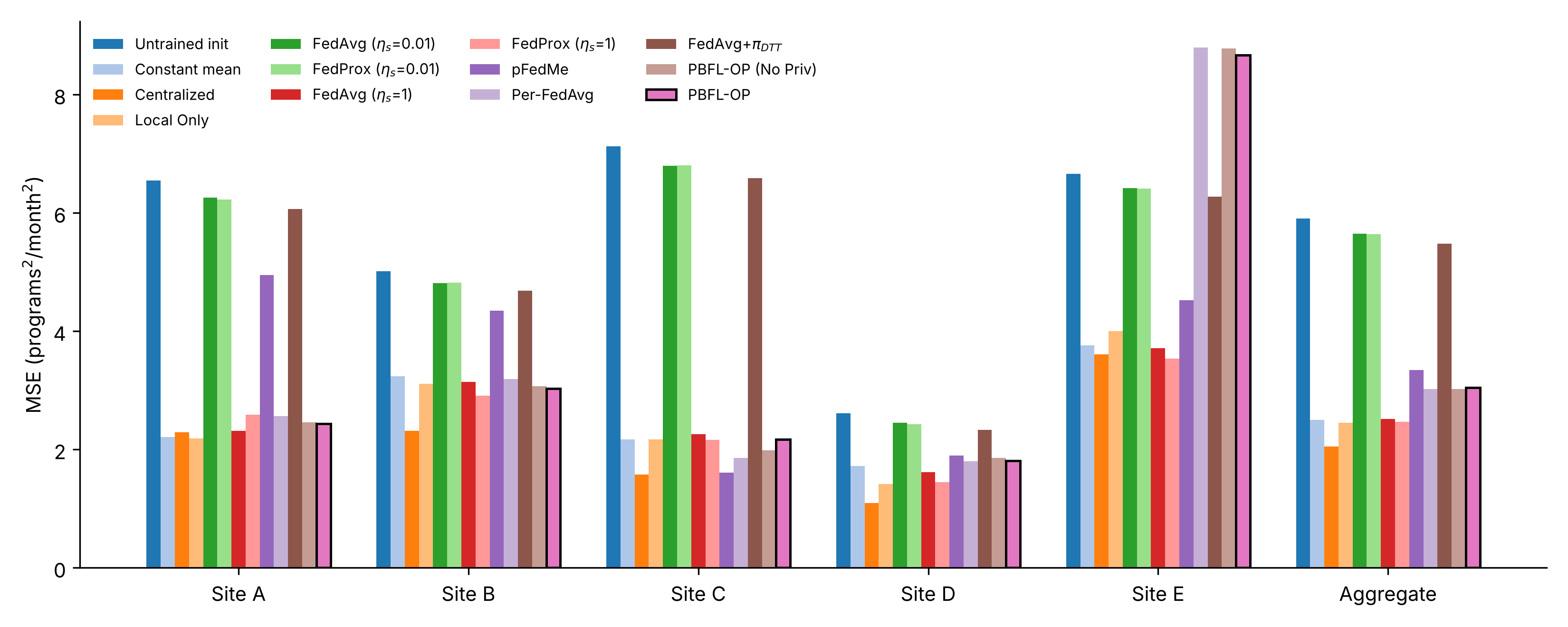}
  \caption{Skill acquisition rate MSE
  (programs$^2$/month$^2$) at seed~42 for PBFL-OP, its ablation, and 11 baselines and references
  ($R=50$, $\sigma_0=1.0$).}
  \label{fig:mse_bar}
\end{figure}

Table~\ref{tab:mse} and Fig.~\ref{fig:mse_bar} report acquisition-rate MSE at seed~42. PBFL-OP reaches a pooled MSE of $3.047$ (root mean squared error, RMSE, $=1.746$ programs/month). This value is $46.0\%$ below FedAvg with the shared server step $\eta_s=0.01$ ($5.647$), but that baseline is nearly untrained: the randomly initialized network scores $5.908$, and the three-seed means are $5.997$ for FedAvg and $6.294$ for the untrained network (Table~\ref{tab:multiseed}). With the standard server step, FedAvg scores $2.517$ and FedProx $2.467$ at seed~42, and the constant-mean predictor scores $2.502$ (RMSE $=1.582$). All three are lower than PBFL-OP.

Among the personalized methods, PBFL-OP is within $0.7\%$ of Per-FedAvg ($3.026$) and $8.8\%$ below pFedMe ($3.342$). Neither baseline offers a privacy guarantee. The Centralized oracle reaches $2.053$ (RMSE $=1.433$), and Local Only reaches $2.454$. Site~E (rural telehealth, 15 test clients) drives the pooled gap: PBFL-OP records $8.670$ there, against $4.000$ for Local Only and $3.714$ for FedAvg ($\eta_s=1$). Per-FedAvg shows the same Site~E error ($8.798$), which points to the meta-learned shared initialization and not to the privacy mechanism. In the site-mean column, PBFL-OP ($3.624$) is above pFedMe ($3.464$), so the pooled advantage over pFedMe does not hold when sites are weighted equally.

Over three seeds, PBFL-OP reaches $3.112\pm0.290$, against $2.494\pm0.026$ for FedAvg ($\eta_s=1$) and $2.502$ for the constant predictor (Table~\ref{tab:multiseed}). In this cohort, PBFL-OP therefore does not improve acquisition-rate accuracy over a federated model with a standard server step. PBFL-OP (No Priv) reaches $3.022$ at seed~42, so the nominal privacy mechanism costs $0.8\%$ in pooled MSE, a difference smaller than the seed-to-seed standard deviation.

\begin{table}[!ht]
\centering
\small
\caption{Skill acquisition rate MSE ($\downarrow$, programs$^2$/month$^2$) at seed~42 ($R=50$, $\sigma_0=1.0$). Pooled: all 142 test clients. Site mean: mean of the five per-site values.}
\label{tab:mse}
\begin{tabular}{lccccccc}
\toprule
\textbf{Method} & \textbf{Site A} & \textbf{Site B} & \textbf{Site C} & \textbf{Site D} & \textbf{Site E} & \textbf{Pooled} & \textbf{Site mean} \\
\midrule
Untrained initialization & 6.546 & 5.012 & 7.123 & 2.612 & 6.662 & 5.908 & 5.591 \\
Constant mean & 2.215 & 3.236 & 2.175 & 1.724 & 3.765 & 2.502 & 2.623 \\
Centralized & 2.288 & 2.314 & 1.577 & 1.093 & 3.613 & 2.053 & 2.177 \\
Local Only & 2.188 & 3.108 & 2.175 & 1.417 & 4.000 & 2.454 & 2.578 \\
FedAvg ($\eta_s{=}0.01$) & 6.256 & 4.814 & 6.796 & 2.450 & 6.423 & 5.647 & 5.348 \\
FedProx ($\eta_s{=}0.01$) & 6.223 & 4.825 & 6.804 & 2.431 & 6.415 & 5.641 & 5.340 \\
FedAvg ($\eta_s{=}1$) & 2.317 & 3.141 & 2.264 & 1.621 & 3.714 & 2.517 & 2.611 \\
FedProx ($\eta_s{=}1$) & 2.586 & 2.907 & 2.166 & 1.449 & 3.535 & 2.467 & 2.529 \\
pFedMe & 4.949 & 4.345 & 1.611 & 1.897 & 4.521 & 3.342 & 3.464 \\
Per-FedAvg & 2.564 & 3.188 & 1.861 & 1.800 & 8.798 & 3.026 & 3.642 \\
FedAvg+$\pi_{\mathrm{DTT}}$ & 6.067 & 4.686 & 6.586 & 2.335 & 6.272 & 5.478 & 5.189 \\
PBFL-OP (No Priv) & 2.464 & 3.071 & 1.989 & 1.857 & 8.778 & 3.022 & 3.632 \\
\textbf{PBFL-OP} & 2.435 & 3.033 & 2.175 & 1.809 & 8.670 & 3.047 & 3.624 \\
\bottomrule
\end{tabular}
\end{table}

\subsection{Protocol Classification (Cohen's $\kappa$)}
Table~\ref{tab:kappa} reports $\kappa$ for DTT/NET protocol classification at seed~42. PBFL-OP reaches $\kappa=1.000$ at every site and on all three seeds (Table~\ref{tab:multiseed}). The constant predictor and the $\eta_s=0.01$ versions of FedAvg, FedProx and FedAvg+$\pi_{\mathrm{DTT}}$ remain at $\kappa=0.000$ at seed~42. With $\eta_s=1$, FedAvg and FedProx reach a pooled $\kappa=0.958$ and a site-mean $\kappa=0.907$, and they fail only at Site~A ($\kappa=0.534$). On seed~7, FedProx with $\eta_s=0.01$ yields a pooled $\kappa=-0.941$ and a negative $\kappa$ at all five sites, which means largely inverted protocol labels; this drives its negative mean in Table~\ref{tab:multiseed}.

The pooled column also rewards a model that separates sites with different label prevalence, so it exceeds the site mean for several methods. Local Only reaches $0.958$ pooled and $0.768$ as a site mean, and pFedMe reaches $0.829$ pooled and $0.595$ as a site mean. Site-mean $\kappa$ exceeds $0.90$ for PBFL-OP ($1.000$), PBFL-OP (No Priv) ($0.957$), Centralized ($0.952$), Per-FedAvg ($0.928$), and FedAvg and FedProx with $\eta_s=1$ ($0.907$). The advantage of PBFL-OP over these methods is confined to Site~A, where about $91\%$ of the labels are DTT and the 36 test clients contain few minority-class cases, so a single misclassification moves $\kappa$ substantially.

The protocol labels in the synthetic cohort are a deterministic function of
three model inputs: Vineland ABC, ADOS-2 CSS and the per-client DTT
indicator, and it equals the DTT indicator for $96.3\%$ of the 710 clients. A $\kappa$ of $1.000$ is therefore attainable by construction and
is not a general accuracy claim. On real ABA data, clinician judgment and
treatment history introduce label noise, and $\kappa$ would fall below
$1.0$. Under identical inputs, global averaging with $\eta_s=0.01$ drives $\kappa$ to zero, whereas a standard server step recovers a pooled $\kappa$ of $0.958$. The benefit of personalization is therefore limited to the remaining gap.

\begin{table}[t]
\centering
\small
\caption{Cohen's $\kappa$ for DTT/NET protocol classification ($\uparrow$;
chance $=0$) at seed~42 ($R=50$, $\sigma_0=1.0$). Pooled: all 142 test clients. Site mean: mean of the five per-site values.}
\label{tab:kappa}
\begin{tabular}{lccccccc}
\toprule
\textbf{Method} & \textbf{Site A} & \textbf{Site B} & \textbf{Site C} & \textbf{Site D} & \textbf{Site E} & \textbf{Pooled} & \textbf{Site mean} \\
\midrule
Untrained initialization & 0.000 & 0.000 & 0.000 & 0.000 & 0.000 & 0.000 & 0.000 \\
Constant mean & 0.000 & 0.000 & 0.000 & 0.000 & 0.000 & 0.000 & 0.000 \\
Centralized & 1.000 & 1.000 & 1.000 & 0.759 & 1.000 & 0.972 & 0.952 \\
Local Only & 0.000 & 1.000 & 1.000 & 1.000 & 0.842 & 0.958 & 0.768 \\
FedAvg ($\eta_s{=}0.01$) & 0.000 & 0.000 & 0.000 & 0.000 & 0.000 & 0.000 & 0.000 \\
FedProx ($\eta_s{=}0.01$) & 0.000 & 0.000 & 0.000 & 0.000 & 0.000 & 0.000 & 0.000 \\
FedAvg ($\eta_s{=}1$) & 0.534 & 1.000 & 1.000 & 1.000 & 1.000 & 0.958 & 0.907 \\
FedProx ($\eta_s{=}1$) & 0.534 & 1.000 & 1.000 & 1.000 & 1.000 & 0.958 & 0.907 \\
pFedMe & 0.000 & 1.000 & 0.727 & 1.000 & 0.250 & 0.829 & 0.595 \\
Per-FedAvg & 0.640 & 1.000 & 1.000 & 1.000 & 1.000 & 0.972 & 0.928 \\
FedAvg+$\pi_{\mathrm{DTT}}$ & 0.000 & 0.000 & 0.000 & 0.000 & 0.000 & 0.000 & 0.000 \\
PBFL-OP (No Priv) & 0.786 & 1.000 & 1.000 & 1.000 & 1.000 & 0.986 & 0.957 \\
\textbf{PBFL-OP} & 1.000 & 1.000 & 1.000 & 1.000 & 1.000 & 1.000 & 1.000 \\
\bottomrule
\end{tabular}
\end{table}

\begin{table}[!ht]
\centering
\small
\caption{MSE and Cohen's $\kappa$ over three initialization seeds
(42, 7, 123): mean $\pm$ sample SD, pooled and as the mean of the five site values ($R=50$, $\sigma_0=1.0$ for PBFL-OP).}
\label{tab:multiseed}
\begin{tabular}{lcccc}
\toprule
 & \multicolumn{2}{c}{\textbf{MSE}} & \multicolumn{2}{c}{$\bm{\kappa}$} \\
\cmidrule(lr){2-3}\cmidrule(lr){4-5}
\textbf{Method} & \textbf{Pooled} & \textbf{Site mean} & \textbf{Pooled} & \textbf{Site mean} \\
\midrule
Untrained initialization & $6.294\pm0.384$ & $5.951\pm0.359$ & $-0.236\pm0.408$ & $-0.161\pm0.279$ \\
Constant mean & $2.502\pm0.000$ & $2.623\pm0.000$ & $0.000\pm0.000$ & $0.000\pm0.000$ \\
Centralized & $1.767\pm0.353$ & $1.862\pm0.380$ & $0.977\pm0.008$ & $0.954\pm0.022$ \\
Local Only & $3.433\pm1.644$ & $3.835\pm2.072$ & $0.953\pm0.022$ & $0.797\pm0.027$ \\
FedAvg ($\eta_s{=}0.01$) & $5.997\pm0.315$ & $5.673\pm0.293$ & $-0.005\pm0.008$ & $-0.008\pm0.014$ \\
FedProx ($\eta_s{=}0.01$) & $5.948\pm0.324$ & $5.626\pm0.302$ & $-0.314\pm0.543$ & $-0.219\pm0.380$ \\
FedAvg ($\eta_s{=}1$) & $2.494\pm0.026$ & $2.595\pm0.028$ & $0.958\pm0.000$ & $0.907\pm0.000$ \\
FedProx ($\eta_s{=}1$) & $2.608\pm0.128$ & $2.647\pm0.108$ & $0.958\pm0.000$ & $0.907\pm0.000$ \\
pFedMe & $3.261\pm0.089$ & $3.308\pm0.164$ & $0.915\pm0.074$ & $0.803\pm0.180$ \\
Per-FedAvg & $3.103\pm0.451$ & $3.568\pm0.515$ & $0.991\pm0.016$ & $0.976\pm0.042$ \\
FedAvg+$\pi_{\mathrm{DTT}}$ & $5.807\pm0.322$ & $5.495\pm0.300$ & $0.000\pm0.000$ & $0.000\pm0.000$ \\
PBFL-OP (No Priv) & $2.993\pm0.377$ & $3.461\pm0.453$ & $0.995\pm0.008$ & $0.986\pm0.025$ \\
\textbf{PBFL-OP} & $3.112\pm0.290$ & $3.537\pm0.421$ & $1.000\pm0.000$ & $1.000\pm0.000$ \\
\bottomrule
\end{tabular}
\end{table}

\subsection{Privacy-Utility Tradeoff}

Table~\ref{tab:privacy} reports pooled MSE, $\kappa$, the nominal and exact privacy budgets and the membership-inference (MIA) advantage bound for PBFL-OP at five noise levels (seed~42, $R=50$). Each column is labeled by its nominal $\varepsilon$. Relative to PBFL-OP (No Priv) ($\text{MSE}=3.022$), noise changes pooled MSE by $-1.4\%$ to $+5.3\%$, and $\kappa$ stays between $0.986$ and $1.000$. MSE is not monotone in $\varepsilon$. The columns $\varepsilon=1.0$ ($\sigma=1.010$) and $\varepsilon=1.435$ ($\sigma=1.000$) use almost the same noise, yet differ by $4.4\%$ in MSE ($3.181$ against $3.047$), which shows the size of run-to-run variation. Across the three seeds, PBFL-OP has a standard deviation of $0.290$, so none of these differences is measurable.

A noise sanity check supports the same reading. With $\sigma_0=100$, one hundred times the default, PBFL-OP reaches an average MSE of $3.246$ over the three seeds against $3.112$ at $\sigma_0=1$, and $\kappa$ stays at $1.000$ (Table~\ref{tab:sanity}). The paired differences are $+0.165$, $+0.333$ and $-0.097$ at seeds 42, 7 and 123. Noise of this size would destroy a model that relied on the shared heads. The heads influence the site models weakly, because the server step is 0.01 and each site then runs 20 personalization steps per round. In Table~\ref{tab:privacy}, the curve therefore shows that the noise is harmless in this design. It does not measure the utility cost of a binding privacy constraint.

Nominal $\varepsilon$ understates the budget. At the default $\sigma_0=1$, exact accounting gives $\varepsilon=2.34$ for 50 subsampled steps and $3.51$ for 250 steps. The column labeled $\varepsilon=4.0$ ($\sigma=0.456$) corresponds to $\varepsilon=15.2$. Membership advantage is bounded by $e^{\varepsilon}-1$~\citep{Yeom2018}, which exceeds 1 at these budgets; under the tighter bound $(e^{\varepsilon}-1+2\delta)/(e^{\varepsilon}+1)$~\citep{Humphries2023}, the nominal default gives $0.616$ and the exact value gives $0.825$. These bounds cap the advantage of an adversary observing all transmitted updates, as long as the per-record sensitivity assumption holds. We did not measure empirical attack success, so the gap between each bound and realized leakage remains open.

\begin{table}[!ht]
\centering
\small
\caption{Privacy-utility trade-off of PBFL-OP ($\delta=10^{-5}$, seed~42, $R=50$). Columns are labeled by nominal $\varepsilon$; the exact values assume per-record clipping. $^*$Default operating point; No Priv reference MSE $=3.022$.}
\label{tab:privacy}
\begin{tabular}{lccccc}
\toprule
Nominal $\varepsilon$ & 0.5 & 1.0 & 1.435$^*$ & 1.5 & 4.0 \\ \midrule
$\sigma$ & 1.717 & 1.010 & 1.000 & 0.786 & 0.456 \\
Agg.\ MSE & 3.041 & 3.181 & \textbf{3.047} & 2.979 & 3.178 \\
$\kappa$ & 0.986 & 1.000 & 1.000 & 0.986 & 0.986 \\
$\Delta$ vs.\ No Priv.\ (\%) & $+$0.6 & $+$5.3 & $+$0.8 & $-$1.4 & $+$5.1 \\ \midrule
Exact $\varepsilon$, 50 steps & 0.77 & 2.29 & 2.34 & 4.31 & 15.21 \\
Exact $\varepsilon$, 250 steps & 1.4 & 3.4 & 3.5 & 6.2 & 30.0 \\
MIA bound, nominal $\varepsilon$ & 0.245 & 0.462 & 0.616 & 0.635 & 0.964 \\
MIA bound, exact $\varepsilon$ (50 steps) & 0.365 & 0.816 & 0.825 & 0.973 & 1.000 \\
\bottomrule
\end{tabular}
\end{table}

\begin{table}[!ht]
\centering
\small
\caption{Noise sanity check: PBFL-OP with noise multiplier $\sigma_0=1$ and $\sigma_0=100$ (pooled MSE and $\kappa$, $R=50$).}
\label{tab:sanity}
\begin{tabular}{lcccc}
\toprule
 & \multicolumn{2}{c}{\textbf{MSE}} & \multicolumn{2}{c}{$\bm{\kappa}$} \\
\cmidrule(lr){2-3}\cmidrule(lr){4-5}
\textbf{Seed} & $\sigma_0=1$ & $\sigma_0=100$ & $\sigma_0=1$ & $\sigma_0=100$ \\
\midrule
42 & 3.047 & 3.212 & 1.000 & 1.000 \\
7 & 3.429 & 3.762 & 1.000 & 1.000 \\
123 & 2.859 & 2.763 & 1.000 & 1.000 \\
\midrule Mean & 3.112 & 3.246 & 1.000 & 1.000 \\
\bottomrule
\end{tabular}
\end{table}

\section{Limitations}\label{sec:limitations}

Four limitations bound the current claims. Each names the experiment or algorithmic change that would remove it.

\begin{enumerate}
\item \emph{Privacy guarantee.} The implementation clips the whole site update and clips mini-batch gradients at 5.0, so the influence of one client on a transmitted update is not bounded by $C_r$. Batch normalization in the encoder also couples the clients in a mini-batch. If a whole site is the protected unit and sampling gives no amplification, the same mechanism gives $\varepsilon=58.9$ at $\sigma_0=1$. The threshold $C_r$ is a quantile of non-private norms. The fix is per-example gradient clipping in the local steps, group normalization in place of batch normalization and a private estimate of $C_r$~\citep{Andrew2021}, followed by exact accounting over all $RK_{\mathrm{inner}}$ steps.
\item \emph{Contribution of the shared heads.} PBFL-OP does not improve acquisition-rate MSE over FedAvg with a standard server step, and noise multipliers of 1 and 100 give similar results. The next experiment sweeps the server step and the proximal weight $\lambda$ for PBFL-OP and Per-FedAvg, and gives every method the same tuning budget on a validation split.
\item \emph{Baseline parity.} Gradient clipping, regularization weights and training budgets differ across methods (Section~\ref{sec:baselines}). Re-running all methods with one clipping rule and one step budget would remove this confound.
\item \emph{Evaluation variance.} The test sets hold 15 to 44 clients, and one cohort and split serve all seeds. Resampling the cohort over 10 data seeds and reporting bootstrap intervals would quantify the variance that three initialization seeds omit.
\end{enumerate}

\section{Conclusion}\label{sec:conclusion}
Multi-site ABA outcome prediction needs data that no single clinic holds and that privacy law prevents clinics from pooling. We presented PBFL-OP, a federated learning system that keeps each site's temporal encoder on site, shares meta-learned prediction heads and perturbs each transmitted head update with clipped Gaussian noise.

On a synthetic five-site cohort of 710 clients, PBFL-OP classified DTT/NET protocols with $\kappa=1.000$ at every site and on all three seeds, against $0.958$ pooled and $0.907$ site mean for FedAvg with a standard server step. For acquisition rate, PBFL-OP reached an MSE of $3.112\pm0.290$, which is higher than FedAvg with a standard server step ($2.494\pm0.026$) and a constant-mean predictor ($2.502$). Noise multipliers of 1 and 100 gave MSE of $3.112$ and $3.246$, so the privacy-utility results do not measure a binding trade-off. The nominal budget $\varepsilon=1.435$ corresponds to $\varepsilon=2.34$ under exact accounting, conditional on per-record clipping that the current implementation does not enforce.

Future work will add per-example clipping and group normalization to the local steps, tune all methods under one budget and validate protocol classification on IRB-approved multi-site data.

\section*{Conflict of Interest}
Author AA and KDcare ABA Services are named as the owners of the PBFL-OP software described in this article. Author FA is the owner of KDcare ABA Services, which plans to use the software commercially. The software is free for academic and non-commercial research; commercial use requires a separate written license from the owners (see the LICENSE file in the code repository). The remaining authors declare that the research was conducted in the absence of any commercial or financial relationships that could be construed as a potential conflict of interest.

\section*{Author Contributions}
AA: Conceptualization, Methodology, Software, Formal analysis, Investigation, Writing -- original draft, Writing -- review \& editing. MM: Writing -- review \& editing. NA: Validation (verification of the results against the code and of the references), Writing -- review \& editing (methodology review). FA: Domain expertise (ABA), Validation, Writing -- review \& editing. SA: Supervision, Conceptualization (mathematical formulation), Writing -- review \& editing.

\section*{Funding}
This research received no specific grant from any funding agency in the public, commercial or not-for-profit sectors.

\section*{Acknowledgments}
The authors thank the ABA clinical community for domain expertise and feedback on the system design.

\section*{Generative AI statement}
The authors declare that generative AI was used in the preparation of this manuscript. AI-assisted writing tools were used to improve language clarity and manuscript style. The authors reviewed and edited all content and take full responsibility for the content of the publication.

\section*{Data Availability Statement}
No real patient data were used in this study. All results are derived from a statistically calibrated synthetic cohort generated by the simulation code available at \url{https://github.com/aaallami/PBFL-OP}, which also holds the saved results of every run reported here. The code is released under an academic-use license that permits free non-commercial research use and requires a written agreement for commercial use (see the LICENSE file in the repository).

\section*{Ethics Statement}
This study did not involve human participants, human tissue or personal
data of any kind. All experiments were conducted exclusively on a
statistically calibrated synthetic cohort generated algorithmically from
published population norms~\citep{Sparrow2016,Lord2012,Sallows2005,Hayward2009}.
No real ABA therapy session records, client records, diagnostic
assessments or identifiable information were accessed or used at any
stage. Because the study involves no human subjects, no ethics committee
approval or participant consent was required or sought. Any future
clinical validation of PBFL-OP on real ABA data will require IRB approval
at all participating institutions and appropriate patient consent
procedures consistent with HIPAA~\citep{HIPAA2013} and
GDPR~\citep{GDPR2016}.

\bibliographystyle{Frontiers-Harvard}
\bibliography{references}

\end{document}